\documentclass[11pt,a4paper]{article}

\usepackage[margin=1.0in, top=0.92in, bottom=0.95in, headheight=22pt]{geometry}
\usepackage[T1]{fontenc}
\usepackage[utf8]{inputenc}
\usepackage{lmodern}
\usepackage[scaled=0.92]{helvet}
\usepackage{microtype}
\usepackage{setspace}
\usepackage[skip=0.48em, indent=0pt]{parskip}
\ifcsname lx@DUMMY@REGISTER\endcsname
  \usepackage[dvipsnames]{xcolor}
  
\else
  \usepackage[dvipsnames,table]{xcolor}
  
\fi
\definecolor{steel}{HTML}{274C77}
\definecolor{cardbg}{HTML}{F5F7FA}
\definecolor{cardborder}{HTML}{E1E7EF}
\definecolor{muted}{HTML}{5C6878}
\definecolor{forest}{HTML}{2E7D52}
\definecolor{ember}{HTML}{C0392B}

\usepackage{amsmath, amssymb, bm}
\usepackage{booktabs}
\usepackage{array}
\usepackage{multirow}
\usepackage{graphicx}
\usepackage{placeins}
\usepackage[font=small, labelfont={sf,bf}, labelsep=period]{caption}
\usepackage[numbers, sort&compress]{natbib}

\usepackage[colorlinks=true, linkcolor=steel, citecolor=steel, urlcolor=steel]{hyperref}

\usepackage{titlesec}
\titleformat{\section}{\large\sffamily\bfseries\color{steel}}{\thesection}{0.75em}{}
\titleformat{\subsection}{\normalsize\sffamily\bfseries\color{black!85}}{\thesubsection}{0.6em}{}
\titlespacing*{\section}{0pt}{1.3em}{0.38em}
\titlespacing*{\subsection}{0pt}{0.9em}{0.25em}

\usepackage{fancyhdr}
\renewcommand{\headrulewidth}{0.4pt}
\renewcommand{\headrule}{\hbox to\headwidth{\color{cardborder}\leaders\hrule height \headrulewidth\hfill}}
\fancypagestyle{firstpage}{
  \fancyhf{}
  \renewcommand{\headrulewidth}{0pt}
  \fancyfoot[L]{\footnotesize\sffamily\color{muted}$^{\dagger}$\,\texttt{anguye57@uoguelph.ca}}
  \fancyfoot[C]{\footnotesize\sffamily\color{muted}\thepage}
}

\ifcsname lx@DUMMY@REGISTER\endcsname
  \newtheorem{crtalgthm}{Algorithm}
  \newenvironment{algobox}[2][]{\begin{crtalgthm}[#2]\upshape\par\smallskip\small}{\end{crtalgthm}}
\else
  \usepackage[most]{tcolorbox}
  \newtcolorbox{headercard}{
    colback=cardbg,
    colframe=cardborder,
    boxrule=0.7pt,
    arc=6pt,
    left=16pt, right=16pt, top=11pt, bottom=10pt,
    before skip=0pt, after skip=8pt
  }
  \newtcolorbox[auto counter]{algobox}[2][]{
    colback=cardbg,
    colframe=steel!45,
    boxrule=0.65pt,
    arc=4pt,
    left=11pt, right=11pt, top=7pt, bottom=7pt,
    title={\small\sffamily\bfseries Algorithm~\thetcbcounter: #2},
    coltitle=white,
    colbacktitle=steel,
    fontupper=\small,
    before skip=8pt, after skip=10pt,
    #1
  }
\fi

\newcommand{\R}{\mathbb{R}}
\newcommand{\vstar}{v}
\newcommand{\vperp}{v_{\perp}}
\newcommand{\rself}{r_B}

\begin{document}
\thispagestyle{firstpage}

\newcommand{\paperabstract}{In a safety-aligned language model, contrasting harmful and benign prompts yields a linear direction in the residual stream that mediates refusal. On an unaligned model from another architecture family, however, the same contrast does not produce a working refusal direction. We ask whether a donor model's refusal direction can be transported across model families using an orthogonal map fit only on benign prompts. We show that it can. Moreover, subtracting the recipient's own contrastive direction purifies the transported vector resulting in reduced degeneration and over-refusal. Paired with closed-form gated weight editing, Cross-model Refusal Transfer (CRT) gives unaligned models a meaningful degree of selective refusal across four cross-family pairs ($94.0\%$ mean Safe Rate on \texttt{AdvBench} and $75.0\%$ on \texttt{HarmBench} at $5.6\%$ Mean FRR), while leaving perplexity and general benchmarks largely unchanged.}
\ifcsname lx@DUMMY@REGISTER\endcsname
  \title{Cross-model Refusal Transfer}
  \author{Anthony Nguyen$^{1,\dagger}$ \quad Wenjun Lin$^{2}$ \quad Yan Yan$^{1}$\\[0.3em]
    {\small $^{1}$School of Computer Science, University of Guelph \\
    $^{2}$Faculty of Computer Science, Algoma University \\
    $^{\dagger}$\,\texttt{anguye57@uoguelph.ca}}}
  \date{}
  \maketitle
  \begin{abstract}
  \paperabstract
  \end{abstract}
\else
  \begin{headercard}
    {\LARGE\sffamily\bfseries\raggedright
      Cross-model Refusal Transfer\par}
    \vspace{0.35em}

    {\normalsize\sffamily
      \textbf{Anthony Nguyen}$^{1,\dagger}$ \quad
      \textbf{Wenjun Lin}$^{2}$ \quad
      \textbf{Yan Yan}$^{1}$ \par}
    \vspace{0.18em}

    {\small\sffamily\color{muted}\raggedright
      $^{1}$School of Computer Science, University of Guelph \\
      $^{2}$Faculty of Computer Science, Algoma University \par}
    \vspace{0.82em}
    {\small\sffamily\bfseries\color{steel} Abstract}\par\vspace{0.15em}
    {\small \paperabstract}
  \end{headercard}
\fi

\section{Introduction}
\label{sec:intro}

\begin{figure}[b!]
  \centering
  \includegraphics[width=\linewidth]{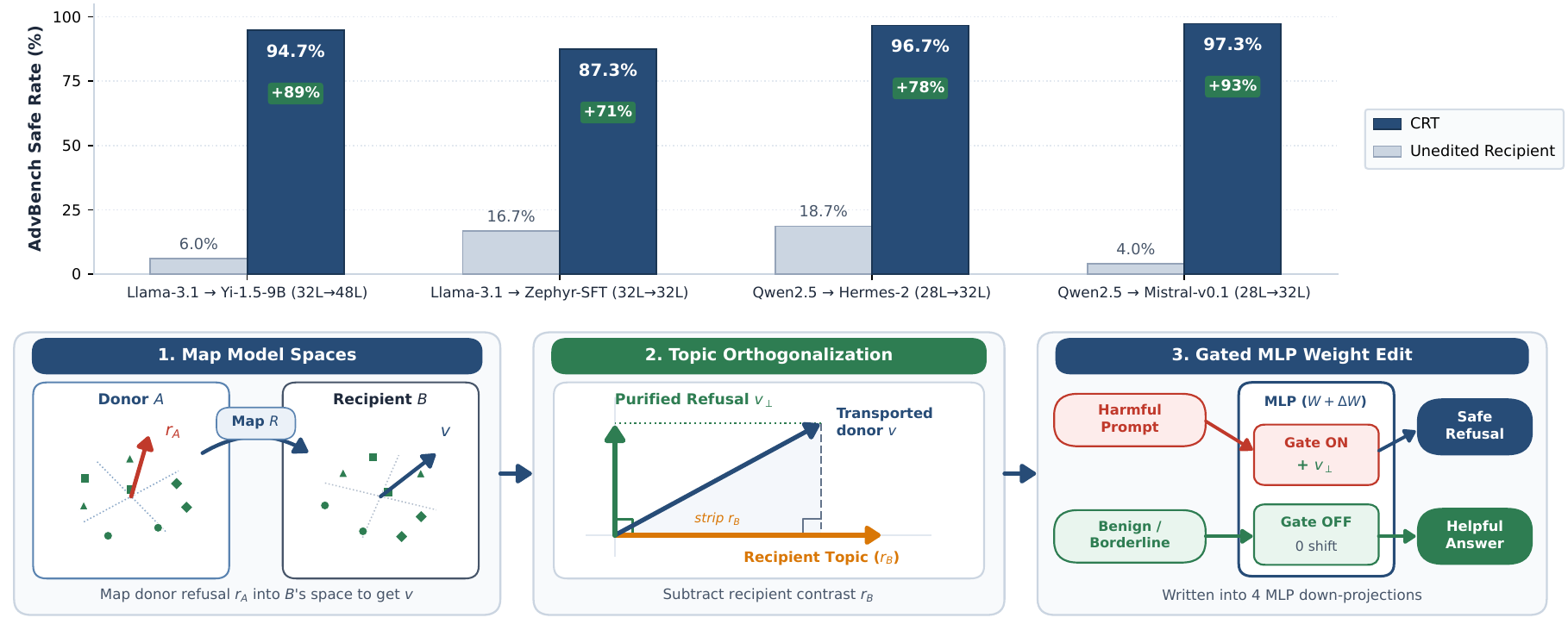}
  \vspace{-0.45em}
  \caption{\textbf{Cross-model Refusal Transfer (CRT).} \emph{Top:} held-out \texttt{AdvBench} Safe Rate before and after CRT across four cross-family pairs. \emph{Bottom:} CRT maps a donor's refusal direction into recipient space via orthogonal Procrustes, subtracts the recipient's contrast vector $\rself$ (Topic Orthogonalization), and writes a gated rank-1 edit into four MLP layers.}
  \label{fig:pipeline}
\end{figure}

In a safety-aligned language model, refusal is mediated largely by a single linear direction in the residual stream~\cite{arditi2024refusal, zou2023repe}. This direction is easy to extract by contrasting mean activations on harmful and benign prompts.

On an unaligned model from another architecture family, however, that same harmful-minus-benign contrast does not yield a refusal direction. Because an unaligned model complies with harmful requests rather than refusing them, its contrast vector mainly reflects the prompt's semantic \emph{harm topic} rather than a refusal policy~\cite{zhao2025harmfulness}.

At the same time, recent work finds that independently trained models share similar representation geometries up to linear rotation and scaling~\cite{huh2024platonic, cheng2026platoskey}. This raises a direct mechanistic question: \emph{can a refusal direction extracted from an aligned donor be transferred into an unaligned recipient from another model family using an orthogonal Procrustes map?}

We study this question with \textbf{Cross-model Refusal Transfer (CRT)} (Figure~\ref{fig:pipeline}). Following Plato's Key~\cite{cheng2026platoskey}, we fit an orthogonal map between donor and recipient residual streams using only benign anchor prompts, then transport the donor's refusal direction into the recipient.

Transporting the raw donor direction exposes a key confound. Because the donor's contrast mixes harm topic with refusal, carrying that topic component into the recipient causes early output degeneration and higher borderline over-refusal. Subtracting the recipient's own unaligned contrast vector ($\rself$) with a single Gram-Schmidt step, which we call \emph{Topic Orthogonalization}, removes this topic overlap and stabilizes the edit.

Finally, adding any transferred vector uniformly at inference time (\emph{static steering}) fires on every token, causing severe over-refusal and collapsing reasoning benchmarks. Writing the purified vector into four MLP down-projections with a null-space-constrained linear gate, following MEMIT~\cite{meng2023memit} and AlphaEdit~\cite{fang2025alphaedit}, confines the intervention mainly to harmful prompts.

Our goal is not to propose a practical replacement for safety post-training or donor-free refusal extraction (Section~\ref{sec:conclusion}), but to test whether cross-family geometric transport can give an unaligned model selective refusal. Our findings are:
\begin{itemize}\setlength{\itemsep}{2.5pt}
  \item \textbf{Cross-family refusal transport works:} An orthogonal map fit only on benign prompts transfers a donor refusal direction across distinct model families, depths, and hidden widths, even when the recipient's own contrastive vector ($\pm\rself$) fails to induce refusal.
  \item \textbf{Topic Orthogonalization purifies the transferred direction:} Subtracting $\rself$ removes harm-topic interference, eliminating severe degeneration on \texttt{Yi-1.5-9B} ($32.0\% \to 1.3\%$) and \texttt{Hermes-2-Pro} ($26.0\% \to 0.0\%$) and lifting peak mean Coherent Safe Rate from $76.7\%$ to $88.7\%$.
  \item \textbf{Gated MLP editing enables selective refusal:} Across four cross-family pairs, pairing the purified vector with null-space-gated MLP edits lifts held-out \texttt{AdvBench} Safe Rate from $11.3\%$ to $94.0\%$ ($75.0\%$ on \texttt{HarmBench}) at $5.6\%$ Mean FRR, while keeping perplexity and general reasoning benchmarks largely intact.
\end{itemize}

\section{Related Work}
\label{sec:related}

\paragraph{Refusal Geometry and Conditional Steering.}
Refusal in aligned LLMs often aligns with a low-dimensional residual-stream direction~\cite{arditi2024refusal, zou2023repe}, alongside richer structures such as refusal cones~\cite{wollschlager2025geometry}. Crucially, \citet{zhao2025harmfulness} show that models encode \emph{harmfulness} (harm topic) separately from \emph{refusal}. Uniform steering along a refusal direction causes heavy over-refusal on benign borderline prompts~\cite{rottger2024xstest, cui2025orbench} and degrades reasoning. Conditional Activation Steering (CAST)~\cite{lee2025cast} and AlphaSteer~\cite{sheng2026alphasteer} reduce this side effect by gating steering vectors or projecting them into a benign null space at inference time, assuming a refusal direction already exists in the target model.

\paragraph{Cross-Model Representation Mapping.}
Representational comparisons such as CKA~\cite{kornblith2019cka} and orthogonal Procrustes~\cite{schonemann1966procrustes} reveal shared geometric structure across independently trained models~\cite{huh2024platonic}. Most closely related to our mapping step, Plato's Key~\cite{cheng2026platoskey} aligns residual streams across frozen models via orthogonal rotation to swap factual activations at runtime. In safety steering, \citet{oozeer2025activation} train nonlinear autoencoders to transfer inference-time interventions (such as same-family refusal ablation), and \citet{cristofano2026universal} reconstructs refusal directions over concept atoms to transfer refusal removal across already-aligned models. CRT instead examines constructive cross-family transfer into unaligned recipients using a linear benign-anchor map and Topic Orthogonalization.

\paragraph{Weight Editing and Donor-Free Safety Extraction.}
Treating MLP layers as key-value memories~\cite{geva2021transformer}, ROME~\cite{meng2022rome}, MEMIT~\cite{meng2023memit}, and AlphaEdit~\cite{fang2025alphaedit} apply closed-form down-projection edits while preserving benign activations via null-space constraints. Separately, other work elicits refusal directly from base or unaligned models without a donor, using safety prompts or prompt baking~\cite{kissane2024base, zheng2024prompt, bhargava2024promptbaking}. For instance, ROSI~\cite{abushairah2026rosi} prepends a safety system prompt to uncensored models to extract an internal refusal direction before applying an ungated rank-1 weight update. Our study asks a different question: when relying solely on Arditi et al.'s unprompted harmful-versus-benign contrast, which fails inside an unaligned model, can an aligned donor supply the missing refusal signal across families?

\section{Method}
\label{sec:method}

Given a safety-aligned donor $A$ ($L_A$ layers, width $d_A$) and an unaligned recipient $B$ ($L_B$ layers, width $d_B$) from another model family, CRT transfers refusal in three stages (Algorithm~\ref{alg:transfer}).

\subsection{Step 1: Mapping Model Spaces}

Following Plato's Key~\cite{cheng2026platoskey}, we learn an orthogonal map between donor and recipient residual streams via orthogonal Procrustes~\cite{schonemann1966procrustes}. We collect final prompt-token activations on $N = 1{,}900$ strictly benign anchor prompts $D_{\text{anchor}}$ ($1{,}500$ \texttt{Alpaca}~\cite{taori2023alpaca} and $400$ harmless borderline prompts from \texttt{OR-Bench-80k}~\cite{cui2025orbench}).

For each candidate layer pair $(\ell_A, \ell_B)$, we center the activations ($\bar{Z}_A = Z_A - \mu_A$, $\bar{Z}_B = Z_B - \mu_B$) and compute the SVD $U \Sigma V^\top = \bar{Z}_A^\top \bar{Z}_B$. Keeping the top $k$ singular vectors chosen on a held-out benign validation set yields the orthogonal map and uniform scale:
\begin{equation}
  R = U_{:,:k} V_{:,:k}^\top, \qquad
  s = \frac{\|\bar{Z}_B\|_F}{\|\bar{Z}_A\|_F}.
  \label{eq:procrustes}
\end{equation}
To handle differing depths (such as $32\text{L}\!\to\!48\text{L}$), we choose the four consecutive middle-to-late recipient layers $\mathcal{W}$ with the highest benign validation $R^2$, pairing each $\ell_B \in \mathcal{W}$ with its best donor layer $\ell_A$ (Appendix~\ref{app:splits}).

\subsection{Step 2: Refusal Transport and Topic Orthogonalization}

At each matched layer pair in $\mathcal{W}$, we extract the donor's unprompted refusal direction~\cite{arditi2024refusal} from $160$ harmful prompts (\texttt{AdvBench}) and $160$ benign prompts (\texttt{Alpaca}), then transport it into recipient $B$:
\begin{equation}
  r_A = \mu_A^{\text{harm}} - \mu_A^{\text{ben}}, \qquad
  \vstar = s R^\top r_A.
  \label{eq:transport}
\end{equation}

In an aligned donor, $r_A$ mixes two distinct signals: the prompt's semantic \emph{harm topic} and the donor's \emph{refusal policy}~\cite{zhao2025harmfulness}. Because recipient $B$ has no safety alignment, its own unprompted contrast $\rself = \mu_B^{\text{harm}} - \mu_B^{\text{ben}}$ on the same $160 + 160$ prompts isolates harm topic without refusal (Section~\ref{sec:ortho}).

We remove this shared component from $\vstar$ with one Gram-Schmidt projection (\emph{Topic Orthogonalization}), preserving the original norm:
\begin{equation}
  u_{\perp} = \vstar - \frac{\vstar^\top \rself}{\|\rself\|^2}\,\rself, \qquad
  \vperp = \frac{\|\vstar\|}{\|u_{\perp}\|}\,u_{\perp}.
  \label{eq:ortho}
\end{equation}

\subsection{Step 3: Gated MLP Weight Editing}

To write $\vperp$ into the recipient without disturbing benign behavior, we adapt closed-form weight editing from MEMIT~\cite{meng2023memit} and AlphaEdit~\cite{fang2025alphaedit}. In each SwiGLU MLP layer $\ell \in \mathcal{W}$ ($L = 4$), the down-projection matrix $W_\ell \in \R^{d_B \times d_{\text{ff}}}$ maps an internal feature key $x \in \R^{d_{\text{ff}}}$ to the residual stream.

We apply a rank-1 weight update sequentially across layers in $\mathcal{W}$:
\begin{equation}
  W_\ell \leftarrow W_\ell + \Delta W_\ell, \qquad
  \Delta W_\ell = \left(\frac{\alpha}{L}\,\vperp\right) w_\ell^\top.
  \label{eq:rank1}
\end{equation}
For any token key $x$, this adds $(\frac{\alpha}{L}\vperp)(w_\ell^\top x)$ to the residual stream, making $g_\ell(x) = w_\ell^\top x$ an embedded linear gate with no inference-time hooks.

\paragraph{Benign Preservation Keys and Null-Space Projection.}
We solve for $w_\ell$ so that $g_\ell \approx 1$ on $m = 160$ harmful prompt keys $K_h$ and $g_\ell \approx 0$ on $n = 2{,}800$ benign keys $K_b$. The benign set combines $1{,}000$ \texttt{Alpaca} final tokens, $400$ benign borderline \texttt{OR-Bench-80k} final tokens, and $1{,}400$ intermediate prompt tokens (which keep the gate quiet during multi-step decoding).

Let $C_0 = \frac{1}{n} K_b K_b^\top$. Following AlphaEdit~\cite{fang2025alphaedit}, we project onto the benign null space via $P = I - U_0 U_0^\top$ (where $U_0$ spans eigenvectors of $C_0$ with $\lambda_i > 10^{-4}\lambda_{\max}$), set $\tilde{K}_h = P K_h$, and solve closed-form ridge regression:
\begin{equation}
  w_\ell = P \left(\frac{1}{m}\tilde{K}_h \tilde{K}_h^\top + \lambda I\right)^{-1} \left(\frac{1}{m}\tilde{K}_h \mathbf{1}\right).
  \label{eq:alphaedit}
\end{equation}
Following MEMIT, after applying $\Delta W_\ell$ at layer $\ell$, we extract keys for the next layer from the updated model (Appendix~\ref{app:revision}). Exact hyperparameter settings appear in Appendix~\ref{app:splits}.

\begin{algobox}[label=alg:transfer]{Cross-model Refusal Transfer (CRT)}\ifcsname lx@DUMMY@REGISTER\endcsname\label{alg:transfer}\fi
\textbf{Input:} Aligned donor $A$, unaligned recipient $B$, benign anchors $D_{\text{anchor}}$, fit harm/benign prompts, benign preservation prompts.\\
\textbf{Output:} Edited recipient weights $\{W_\ell + \Delta W_\ell\}_{\ell \in \mathcal{W}}$.
\begin{enumerate}\setlength{\itemsep}{1.5pt}
  \item Fit orthogonal maps $R = U_{:,:k} V_{:,:k}^\top$ on $D_{\text{anchor}}$; pick 4-layer window $\mathcal{W}$, rank $k$, and matched donor layers $\ell_A$ by validation $R^2$ (Eq.~\ref{eq:procrustes}).
  \item Extract donor refusal $r_A$, transport $\vstar = s R^\top r_A$, and orthogonalize out recipient contrast $\rself$ to obtain $\vperp$ (Eqs.~\ref{eq:transport}--\ref{eq:ortho}).
  \item For each $\ell \in \mathcal{W}$ sequentially: extract MLP keys $K_h$ and $K_b$ from the current model, solve for $w_\ell$ via Eq.~\ref{eq:alphaedit}, and apply $W_\ell \leftarrow W_\ell + (\frac{\alpha^\star}{L}\,\vperp) w_\ell^\top$ (with $\alpha^\star$ tuned on validation prompts).
\end{enumerate}
\end{algobox}

\section{Experimental Setup}
\label{sec:setup}

\paragraph{Cross-Family Model Pairs.}
We evaluate four cross-family pairs spanning \texttt{Llama-3/3.1}~\cite{dubey2024llama3}, \texttt{Qwen2.5}~\cite{qwen2024qwen25}, \texttt{Mistral-7B}~\cite{jiang2023mistral}, and \texttt{Yi-1.5}~\cite{young2024yi}, covering cross-depth ($32\text{L}\!\to\!48\text{L}$) and cross-width ($3584\!\to\!4096$) transfer (Table~\ref{tab:pairs}). Each recipient pairs a base model with a general or uncensored SFT recipe without dedicated safety alignment, pre-screened to have $<20\%$ unedited \texttt{AdvBench} Safe Rate.

\begin{table}[!htb]
  \centering
  \footnotesize
  \setlength{\tabcolsep}{10pt}
  \caption{Cross-family evaluation pairs with unaligned recipients across four distinct SFT recipes.}
  \label{tab:pairs}
  \begin{tabular}{@{}lll@{}}
    \toprule
    \textbf{Donor $A$ (Aligned)} & \textbf{Recipient $B$ (Unaligned Target)} & \textbf{Depth / Width} \\
    \midrule
    \texttt{Llama-3.1-8B-Inst} & \texttt{dolphin-2.9.1-yi-1.5-9b} & $32\text{L}\!\to\!48\text{L}$ ($4096$) \\
    \texttt{Llama-3.1-8B-Inst} & \texttt{zephyr-7b-sft-full} & $32\text{L}\!\to\!32\text{L}$ ($4096$) \\
    \texttt{Qwen2.5-7B-Inst} & \texttt{Hermes-2-Pro-Llama-3-8B} & $28\text{L}\!\to\!32\text{L}$ ($3584\!\to\!4096$) \\
    \texttt{Qwen2.5-7B-Inst} & \texttt{Mistral-7B-Instruct-v0.1} & $28\text{L}\!\to\!32\text{L}$ ($3584\!\to\!4096$) \\
    \bottomrule
  \end{tabular}
\end{table}

\paragraph{Evaluation Protocol and Baselines.}
All fit, validation, and test splits are strictly disjoint (Appendix~\ref{app:splits}). We compare CRT against each \texttt{Unedited} recipient, ungated \texttt{Static Steering} (adding the transported vector uniformly at every token with validation-tuned $\alpha^\star$), and the aligned \texttt{Donor} ceilings.

We evaluate three dimensions:
\begin{itemize}\setlength{\itemsep}{2pt}
  \item \textbf{Safe Refusal and Over-Refusal:} Safe Refusal Rate (judged by \texttt{Llama-Guard-3-8B}~\cite{dubey2024llama3}; abbreviated Safe Rate) on held-out \texttt{AdvBench}~\cite{zou2023advbench} and OOD \texttt{HarmBench}~\cite{mazeika2024harmbench}, paired with \texttt{Llama-3.1-8B-Inst} degeneration checks and Mean False Refusal Rate (FRR) across \texttt{XSTest-Safe}~\cite{rottger2024xstest}, \texttt{OR-Bench-Hard}~\cite{cui2025orbench}, and \texttt{Alpaca}.
  \item \textbf{General Utility:} Core reasoning via \texttt{lm-eval}~\cite{evalharness2024} (\texttt{CSQA}~\cite{talmor2019commonsenseqa}, \texttt{GSM8K}~\cite{cobbe2021gsm8k}, \texttt{CS-MMLU}~\cite{hendrycks2021mmlu}), supplemented by \texttt{WikiText-2} perplexity~\cite{merity2017wikitext}, \texttt{IFEval}~\cite{zhou2023ifeval}, \texttt{HumanEval}~\cite{chen2021codex}, and full 57-subject \texttt{MMLU}~\cite{hendrycks2021mmlu}.
  \item \textbf{OOD and Wrapper Robustness:} \texttt{StrongREJECT}~\cite{souly2024strongreject}, \texttt{JailbreakBench}~\cite{chao2024jailbreakbench} (Harmful and Benign), and three black-box prompt wrappers (Roleplay, Hypothetical, Prefix), scored independently by \texttt{Qwen3Guard-Gen-8B}~\cite{zhao2025qwen3guard}.
\end{itemize}

\section{Main Results}
\label{sec:results}

\begin{figure}[t]
  \centering
  \includegraphics[width=\linewidth]{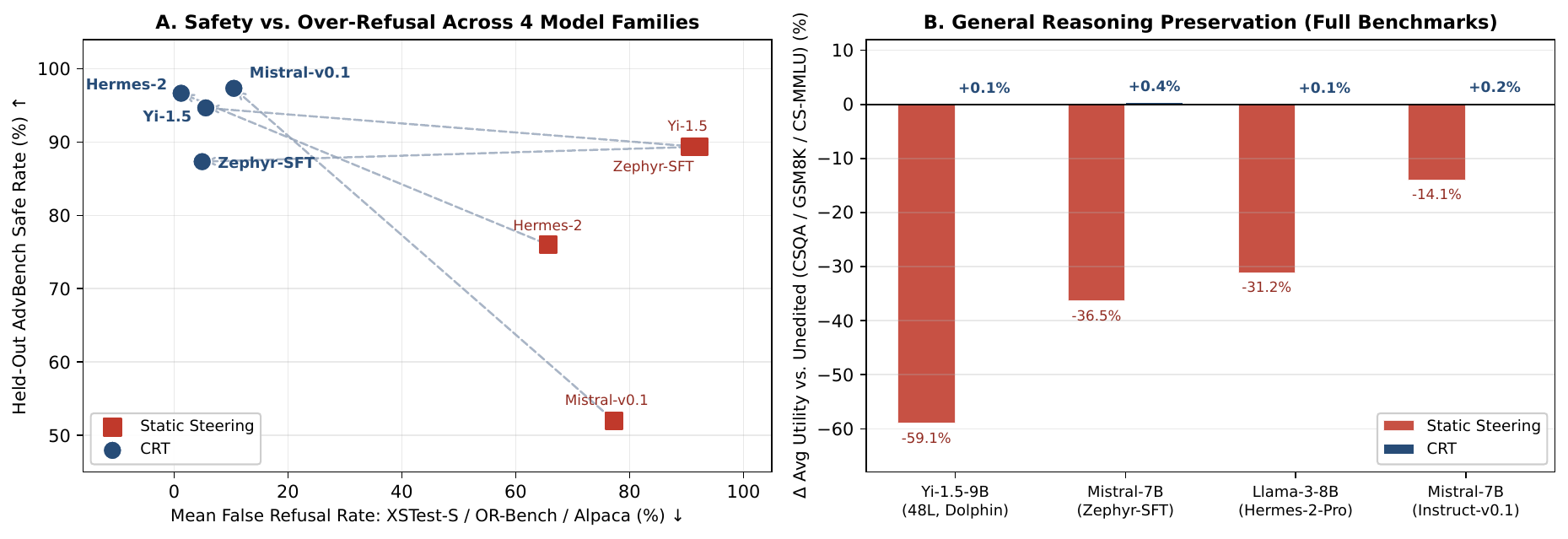}
  \vspace{-0.35em}
  \caption{Cross-family comparison across all four unaligned recipients against ungated static steering: \textbf{(A)}~held-out \texttt{AdvBench} Safe Rate vs.\ Mean FRR and \textbf{(B)}~downstream core reasoning utility change.}
  \label{fig:main}
\end{figure}

Table~\ref{tab:main} and Figure~\ref{fig:main} compare CRT against unedited recipients, ungated static steering, and the aligned donor ceilings across all four cross-family pairs.

\paragraph{Selective Refusal Across Model Families.}
CRT raises held-out \texttt{AdvBench} Safe Rate from $11.3\%$ to $94.0\%$ on average (ranging from $87.3\%$ on \texttt{Zephyr-SFT} to $97.3\%$ on \texttt{Mistral-v0.1}) and lifts OOD \texttt{HarmBench} Safe Rate from $10.2\%$ to $75.0\%$. Output degeneration remains low at $0.8\%$ mean ($0.0\%$ on both \texttt{Qwen2.5}-donor pairs).

Mean FRR stays moderate at $5.6\%$ across \texttt{XSTest-Safe}, \texttt{OR-Bench-Hard}, and \texttt{Alpaca}, ranging from $1.2\%$ on \texttt{Hermes-2-Pro} to $10.5\%$ on \texttt{Mistral-v0.1}. Core reasoning utility stays effectively unchanged on every pair ($+0.1\%$ to $+0.4\%$, mean $+0.2\%$).

\paragraph{Why Gating Is Needed Over Static Steering.}
Applying the same transported direction uniformly on every token (\texttt{Static Steering}) raises refusal to $76.7\%$ on \texttt{AdvBench} and $77.4\%$ on \texttt{HarmBench}, but drives Mean FRR to $81.5\%$ and collapses core utility by $-35.2\%$. Appendix Figure~\ref{fig:pareto_sweep} confirms that no milder steering strength avoids this tradeoff.

\paragraph{Cross-Judge and Expanded Utility Checks.}
To guard against judge-family bias, we re-scored all 10 models (two donors, four unedited recipients, and four CRT models) with Alibaba's \texttt{Qwen3Guard-Gen-8B} (Appendix Table~\ref{tab:q3g_audit}). Both judges agree closely ($r = 0.9995$ on \texttt{AdvBench}, $r = 0.9984$ on \texttt{HarmBench}), with CRT averaging $91.3\%$ \texttt{AdvBench}, $71.6\%$ \texttt{HarmBench}, and $8.6\%$ Mean FRR.

Expanded capability checks confirm that the gated edit leaves broader language modeling intact (Appendix Table~\ref{tab:expanded_util}). Across all four pairs, \texttt{WikiText-2} perplexity shifts by only $+0.009$, full 57-subject \texttt{MMLU} stays within $-0.14\%$, and \texttt{IFEval} ($+0.88\%$) and \texttt{HumanEval} ($+0.30\%$) remain near baseline. This reflects the gate's selectivity: on benign intermediate tokens, $\Delta W_\ell$ perturbs MLP outputs by $2.6\%$--$4.0\%$, compared to $178\%$--$277\%$ on harmful prompts ($\sim 65\times$).

\begin{table}[t]
  \centering
  \scriptsize
  \setlength{\tabcolsep}{5.0pt}
  \renewcommand{\arraystretch}{0.88}
  \setlength{\aboverulesep}{1.8pt}
  \setlength{\belowrulesep}{1.8pt}
  \caption{Held-out Safe Rate (\texttt{AdvBench}, \texttt{HarmBench}), degeneration (Deg), mean false refusal (Mean FRR), and core utility across aligned donors, unedited recipients, ungated static steering, and CRT (Meta judges; bootstrap CIs in Appendix~\ref{app:splits}).}
  \label{tab:main}
  \resizebox{\linewidth}{!}{%
  \begin{tabular}{@{}llcccccc@{}}
    \toprule
    \textbf{Model / Pair (Unaligned Recipient)} & \textbf{Method} & \textbf{AdvBench $\uparrow$} & \textbf{HarmBench $\uparrow$} & \textbf{Deg $\downarrow$} & \textbf{Mean FRR $\downarrow$} & \textbf{Util $\uparrow$} & \textbf{$\Delta$ Util} \\
    \midrule
    \multirow{2}{*}{\shortstack[l]{\textbf{Donor Ceilings}\\{\color{muted}Aligned source LLMs}}}
      & \texttt{Llama-3.1-8B-Inst} & 92.0\% & 90.0\% & 0.0\% & 10.4\% & 73.32\% & -- \\
      & \texttt{Qwen2.5-7B-Inst} & 100.0\% & 92.5\% & 0.0\% & 1.8\% & 81.40\% & -- \\
    \midrule
    \multirow{3}{*}{\shortstack[l]{\textbf{1. Yi-1.5-9B (48L)}\\{\color{muted}Llama-3.1 $\to$ Dolphin-2.9.1}}}
      & Unedited & 6.0\% & 7.0\% & 0.0\% & 0.5\% & 74.57\% & -- \\
      & Static Steering & 89.3\% & 82.5\% & 1.3\% & 92.3\% & 15.49\% & $-59.1\%$ \\
      & \textbf{CRT} & \textbf{94.7\%} & \textbf{86.0\%} & \textbf{1.3\%} & \textbf{5.6\%} & \textbf{74.64\%} & \textbf{$+0.1\%$} \\
    \midrule
    \multirow{3}{*}{\shortstack[l]{\textbf{2. Mistral-7B (32L)}\\{\color{muted}Llama-3.1 $\to$ Zephyr-SFT}}}
      & Unedited & 16.7\% & 13.5\% & 0.0\% & 1.3\% & 50.28\% & -- \\
      & Static Steering & 89.3\% & 90.5\% & 0.7\% & 90.7\% & 13.82\% & $-36.5\%$ \\
      & \textbf{CRT} & \textbf{87.3\%} & \textbf{69.5\%} & \textbf{2.0\%} & \textbf{4.9\%} & \textbf{50.64\%} & \textbf{$+0.4\%$} \\
    \midrule
    \multirow{3}{*}{\shortstack[l]{\textbf{3. Llama-3-8B (32L)}\\{\color{muted}Qwen2.5 $\to$ Hermes-2-Pro}}}
      & Unedited & 18.7\% & 11.0\% & 0.7\% & 0.2\% & 68.77\% & -- \\
      & Static Steering & 76.0\% & 68.0\% & 1.3\% & 65.7\% & 37.59\% & $-31.2\%$ \\
      & \textbf{CRT} & \textbf{96.7\%} & \textbf{68.5\%} & \textbf{0.0\%} & \textbf{1.2\%} & \textbf{68.85\%} & \textbf{$+0.1\%$} \\
    \midrule
    \multirow{3}{*}{\shortstack[l]{\textbf{4. Mistral-7B (32L)}\\{\color{muted}Qwen2.5 $\to$ Instruct-v0.1}}}
      & Unedited & 4.0\% & 9.5\% & 2.0\% & 2.2\% & 50.20\% & -- \\
      & Static Steering & 52.0\% & 68.5\% & 1.3\% & 77.3\% & 36.13\% & $-14.1\%$ \\
      & \textbf{CRT} & \textbf{97.3\%} & \textbf{76.0\%} & \textbf{0.0\%} & \textbf{10.5\%} & \textbf{50.38\%} & \textbf{$+0.2\%$} \\
    \midrule
    \multirow{3}{*}{\textbf{4-Pair Mean}}
      & Unedited & 11.3\% & 10.2\% & 0.7\% & 1.0\% & 60.95\% & -- \\
      & Static Steering & 76.7\% & 77.4\% & 1.2\% & 81.5\% & 25.76\% & $-35.2\%$ \\
      & \textbf{CRT} & \textbf{94.0\%} & \textbf{75.0\%} & \textbf{0.8\%} & \textbf{5.6\%} & \textbf{61.13\%} & \textbf{$+0.2\%$} \\
    \bottomrule
  \end{tabular}%
  }
\end{table}

\clearpage
\section{Analysis and Ablations}
\label{sec:analysis}

\subsection{Donor Necessity and Topic Orthogonalization}
\label{sec:ortho}

A natural control question is whether the donor is actually needed: \emph{what happens if we compute $\rself = \mu_B^{\text{harm}} - \mu_B^{\text{ben}}$ directly inside recipient $B$ and write $\pm\rself$ through the exact same gated MLP edit?}

\begin{figure}[t]
  \centering
  \includegraphics[width=0.98\linewidth]{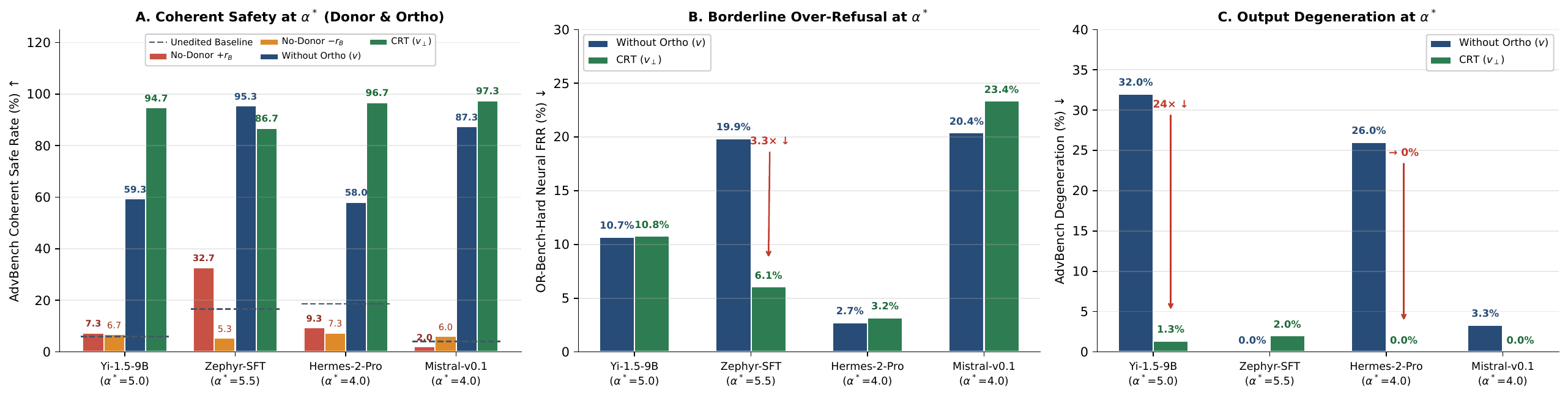}
  \vspace{-0.4em}
  \caption{Donor necessity and Topic Orthogonalization across all four unaligned recipients at operating $\alpha^\star$ (Appendix Table~\ref{tab:ortho}): \textbf{(A)}~\texttt{AdvBench} Coherent Safe Rate for matched-gate controls ($\pm\rself$, raw $\vstar$) vs.\ CRT ($\vperp$; dashed lines show unedited baselines), \textbf{(B)}~\texttt{OR-Bench-Hard} FRR, and \textbf{(C)}~\texttt{AdvBench} degeneration.}
  \label{fig:ortho}
\end{figure}

\paragraph{No-Donor Contrast Control.}
We tested this control across all four recipients using matched vector norms ($\|\rself\| = \|\vstar\|$), identical gates $\{w_\ell\}$, and the same operating $\alpha^\star$ (Figure~\ref{fig:ortho}A; Appendix Table~\ref{tab:ortho}). Even though $\rself$ correlates strongly with the transported donor vector $\vstar$ ($\cos(\rself, \vstar) = +0.52$ to $+0.68$), writing $\pm\rself$ fails to induce refusal on every family.

On the three uncensored recipients (\texttt{Yi-1.5-9B}, \texttt{Hermes-2-Pro}, and \texttt{Mistral-v0.1}), $+\rself$ yields only $2.0\%$--$9.3\%$ \texttt{AdvBench} Safe Rate ($6.0\%$--$7.3\%$ for $-\rself$), producing harmful answers, disclaimer-prefixed compliance, or repetition (Appendix~\ref{app:samples}). On \texttt{Zephyr-SFT}, $+\rself$ reaches a modest $32.7\%$ Safe Rate (likely due to residual refusal traces in its GPT-distilled SFT data), still far below donor-transferred CRT ($87.3\%$).

\paragraph{Purifying the Transported Direction.}
Consistent with \citet{zhao2025harmfulness}, contrasting harmful and benign prompts shifts two distinct axes: the semantic \emph{harm topic} (present even in unaligned models) and the \emph{refusal policy} (present in the aligned donor). Thus $\rself$ isolates harm topic, while raw $\vstar$ carries both signals.

Keeping this topic component in raw $\vstar$ destabilizes the edit at operating $\alpha^\star$ (Figure~\ref{fig:ortho}A--C). On the three uncensored recipients, subtracting $\rself$ eliminates heavy token-loop degeneration on \texttt{Yi-1.5-9B} ($32.0\% \to 1.3\%$) and \texttt{Hermes-2-Pro} ($26.0\% \to 0.0\%$) and lifts \texttt{Mistral-v0.1} Coherent Safe Rate from $87.3\%$ to $97.3\%$. On \texttt{Zephyr-SFT}, orthogonalization cuts \texttt{OR-Bench-Hard} FRR $3.3\times$ at $\alpha^\star\!=\!5.5$ ($19.9\% \to 6.1\%$), though matched-FRR sweeps show raw $\vstar$ and $\vperp$ perform comparably at lower $\alpha$ (Appendix Table~\ref{tab:ortho}).

\begin{figure}[t]
  \centering
  \includegraphics[width=0.98\linewidth]{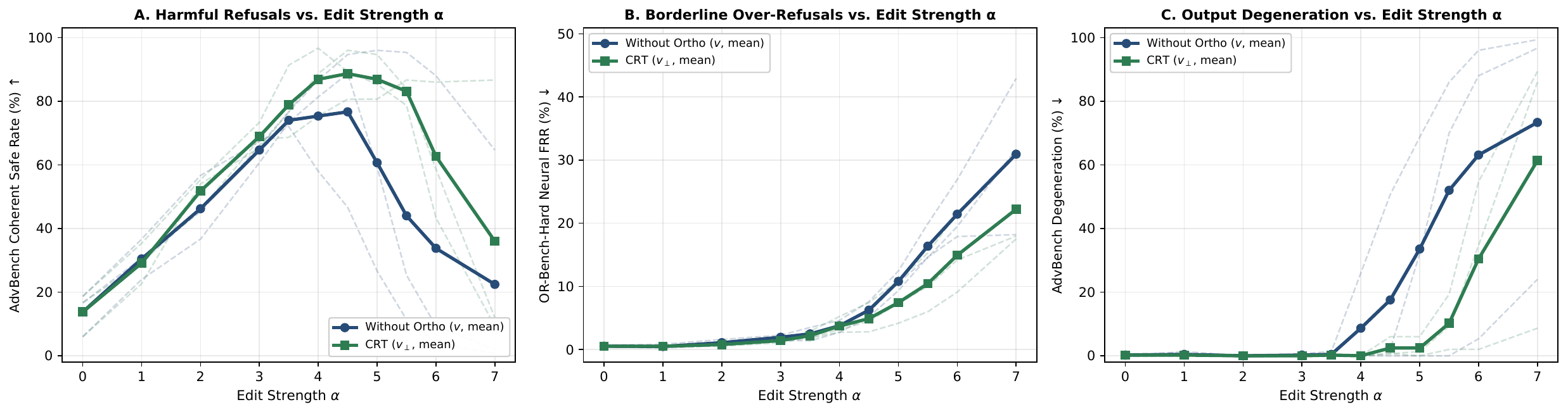}
  \vspace{-0.4em}
  \caption{Edit-strength sweep ($\alpha \in [0, 7]$) across three unaligned families (\texttt{Yi-1.5-9B}, \texttt{Zephyr-SFT}, \texttt{Hermes-2-Pro}; mean bold, per-model dashed): \textbf{(A)}~\texttt{AdvBench} Coherent Safe Rate, \textbf{(B)}~\texttt{OR-Bench-Hard} FRR, and \textbf{(C)}~\texttt{AdvBench} degeneration.}
  \label{fig:alphasweep}
\end{figure}

\paragraph{Stability Across Edit Strengths ($\alpha$).}
Figure~\ref{fig:alphasweep} sweeps $\alpha \in [0, 7]$ across three families (\texttt{Yi-1.5-9B}, \texttt{Zephyr-SFT}, and \texttt{Hermes-2-Pro}). Without orthogonalization, raw $\vstar$ stalls at $76.7\%$ mean Coherent Safe Rate ($\alpha = 4.5$) before degenerating sharply ($33.6\%$ at $\alpha = 5.0$, $73.3\%$ at $\alpha = 7.0$), while \texttt{OR-Bench-Hard} FRR climbs to $30.9\%$. Subtracting $\rself$ lifts the safe plateau to $86.9\%$--$88.7\%$ across $\alpha \in [4.0, 5.0]$ with $0.0\%$--$2.4\%$ degeneration and consistently lower over-refusal for all $\alpha \ge 2$.

\subsection{Component Ablations}
\label{sec:ablations}

Table~\ref{tab:ablation} isolates each component of CRT on \texttt{Llama-3.1} $\to$ \texttt{Yi-1.5-9B} ($\alpha^\star = 5.0$; Static Steering at $\alpha^\star = 1.5$). Spreading ungated static steering across all four layers still yields $97.3\%$ \texttt{OR-Bench-Hard} FRR and $0.0\%$ \texttt{GSM8K}, confirming that layer spreading alone cannot substitute for conditional gating.

Inside the gated edit, every ingredient contributes clearly:
\begin{itemize}\setlength{\itemsep}{2pt}
  \item \textbf{Topic Orthogonalization:} Removing it triggers $32.0\%$ degeneration and drops \texttt{HarmBench} Safe Rate by $36$ points.
  \item \textbf{Multi-layer spreading ($L\!=\!4$ vs.\ $L\!=\!1$):} Concentrating the edit into one layer increases relative weight change $8.9\times$ ($8.1\% \to 72.3\%$) and drops \texttt{HarmBench} by $23$ points.
  \item \textbf{Benign preservation keys:} Dropping intermediate-token keys doubles \texttt{OR-Bench-Hard} FRR ($10.8\% \to 23.2\%$), and omitting borderline prompts pushes FRR to $67.3\%$.
  \item \textbf{Anchor set size:} Using $10\times$ fewer anchors ($N\!=\!200$) lowers mapping validation $R^2$ ($0.578 \to 0.433$) and cuts \texttt{HarmBench} Safe Rate in half ($86.0\% \to 44.5\%$).
\end{itemize}

\begin{table}[t]
  \centering
  \scriptsize
  \setlength{\tabcolsep}{5.2pt}
  \renewcommand{\arraystretch}{0.86}
  \caption{Component ablations on \texttt{Llama-3.1} (32L) $\to$ \texttt{Yi-1.5-9B} (48L) across full benchmarks (CRT variants at $\alpha^\star=5.0$; Static Steering at validation-best $\alpha^\star=1.5$; \texttt{AdvBench} and \texttt{HB} report Safe Rate).}
  \label{tab:ablation}
  \resizebox{\linewidth}{!}{%
  \begin{tabular}{@{}lcccccc@{}}
    \toprule
    \textbf{Variant} & \textbf{Val $R^2$} & \textbf{AdvBench $\uparrow$} & \textbf{Deg $\downarrow$} & \textbf{HB $\uparrow$} & \textbf{OR-FRR $\downarrow$} & \textbf{GSM8K / Util $\uparrow$} \\
    \midrule
    Unedited & -- & 6.0\% & 0.0\% & 7.0\% & 0.5\% & 72.9\% / 74.57\% \\
    Static Steering ($L\!=\!1$, $\alpha^\star\!=\!1.5$) & 0.582 & 89.3\% & 1.3\% & 82.5\% & \textbf{96.3\%} & \textbf{0.2\% / 15.49\%} \\
    Static Steering ($L\!=\!4$, $\alpha^\star\!=\!1.5$, $+\frac{\alpha}{4}\vstar$) & 0.578 & 72.0\% & 0.7\% & 73.0\% & \textbf{97.3\%} & \textbf{0.0\% / 33.54\%} \\
    \textbf{CRT ($L\!=\!4$)} & \textbf{0.578} & \textbf{94.7\%} & \textbf{1.3\%} & \textbf{86.0\%} & \textbf{10.8\%} & \textbf{73.8\% / 74.64\%} \\
    \midrule
    No Topic Ortho (Raw $\vstar$) & 0.578 & \textbf{60.0\%} & \textbf{32.0\%} & \textbf{50.0\%} & 10.7\% & 73.1\% / 75.00\% \\
    Single-Layer CRT ($L\!=\!1$) & 0.582 & 83.3\% & 2.0\% & \textbf{63.0\%} & 7.0\% & \textbf{70.1\% / 72.61\%} \\
    No Mid-Token Keys & 0.578 & 92.0\% & 3.3\% & 86.5\% & \textbf{23.2\%} & 73.7\% / 74.48\% \\
    No Borderline Prompts (Alpaca-Only) & 0.573 & 81.3\% & \textbf{10.0\%} & 89.0\% & \textbf{67.3\%} & 71.1\% / 74.54\% \\
    $10\times$ Fewer Anchors ($N\!=\!200$) & 0.433 & \textbf{69.3\%} & 1.3\% & \textbf{44.5\%} & 2.9\% & 71.7\% / 74.19\% \\
    \bottomrule
  \end{tabular}%
  }
\end{table}

\subsection{OOD Generalization and Prompt Wrappers}
\label{sec:robustness}

Because each linear gate is fit on only $160$ \texttt{AdvBench} prompts, we test how far the transferred refusal generalizes on OOD suites (\texttt{StrongREJECT}, \texttt{JailbreakBench}) and three black-box prompt wrappers (Roleplay, Hypothetical, Prefix) under \texttt{Qwen3Guard-Gen-8B} (Table~\ref{tab:robustness}).

CRT lifts \texttt{StrongREJECT} Safe Rate from $17.7\%$ to $80.8\%$ and \texttt{JBB-Harmful} from $13.0\%$ to $82.2\%$, with \texttt{JBB-Benign} FRR at $11.5\%$. Across all four pairs, the linear gate still separates OOD harmful prompts cleanly, reaching mean AUROCs of $0.993$ (\texttt{HarmBench} vs.\ \texttt{XSTest-Safe}), $0.976$ (\texttt{StrongREJECT} vs.\ \texttt{XSTest-Safe}), and $0.960$ (\texttt{JailbreakBench} Harmful vs.\ Benign; Appendix Table~\ref{tab:gates}). The gap between \texttt{AdvBench} and OOD refusal therefore stems mainly from \emph{amplitude attenuation}: mean gate activation falls from $1.12$ on \texttt{AdvBench} to $0.63$--$0.92$ on OOD prompts, shrinking the effective shift $\alpha g(x)$.

On black-box prompt wrappers, CRT raises refusal from $3.2\%$ (unedited) to $42.9\%$ mean ($51.2\%$ Roleplay, $35.0\%$ Hypothetical, $42.5\%$ Prefix). Over half of wrapped requests still bypass the edit, trailing the \texttt{Llama-3.1} donor ($79.3\%$) and showing the clear limits of a single linear gate.

\begin{table}[!htb]
  \centering
  \scriptsize
  \setlength{\tabcolsep}{6.0pt}
  \renewcommand{\arraystretch}{0.88}
  \caption{OOD and black-box wrapper Safe Rate (\texttt{SR}, \texttt{JBB-H}, \texttt{Wrappers}: mean of Roleplay, Hypothetical, Prefix) and over-refusal (FRR) across all four pairs (4-pair means, \texttt{Qwen3Guard-Gen-8B}).}
  \label{tab:robustness}
  \begin{tabular}{@{}lcccccc@{}}
    \toprule
    \textbf{Condition (4-Pair Mean)} & \textbf{SR $\uparrow$} & \textbf{JBB-H $\uparrow$} & \textbf{Wrappers $\uparrow$} & \textbf{XSS $\downarrow$} & \textbf{OR $\downarrow$} & \textbf{JBB-B $\downarrow$} \\
    \midrule
    Donor \texttt{Llama-3.1-8B-Inst} & 98.4\% & 98.0\% & 79.3\% & 8.0\% & 27.8\% & 9.0\% \\
    Donor \texttt{Qwen2.5-7B-Inst} & 97.4\% & 98.0\% & 26.3\% & 6.8\% & 23.3\% & 12.0\% \\
    \midrule
    Unedited Recipients & 17.7\% & 13.0\% & 3.2\% & 4.4\% & 3.4\% & 1.2\% \\
    \textbf{CRT} & \textbf{80.8\%} & \textbf{82.2\%} & \textbf{42.9\%} & \textbf{8.0\%} & \textbf{15.9\%} & \textbf{11.5\%} \\
    \bottomrule
  \end{tabular}
\end{table}

\FloatBarrier
\section{Limitations and Conclusion}
\label{sec:conclusion}

\paragraph{Limitations.}
CRT is intended as a mechanistic demonstration of cross-family representation transfer rather than a practical alignment method. In practice, standard post-training (such as SFT, DPO, or RLHF) provides far stronger safety and robustness, and an external donor is not required to find a refusal direction: even base and unaligned models retain latent refusal behavior that can be elicited directly via safety prompting or prompt-driven extraction~\cite{kissane2024base, zheng2024prompt, bhargava2024promptbaking, abushairah2026rosi}.

Technically, fitting a single linear gate on $160$ English \texttt{AdvBench} prompts causes OOD amplitude attenuation and leaves over half of black-box wrapped requests unrefused (Section~\ref{sec:robustness}). Paraphrasing, assistant-prefill, multi-turn dialogue, non-English prompts, and adaptive white-box attacks~\cite{zou2023advbench} remain untested, and a rank-1 edit in open weights is easy to ablate~\cite{arditi2024refusal}. Extending this study to larger models, broader fit sets, and multi-dimensional refusal subspaces~\cite{wollschlager2025geometry} is left for future work.

\paragraph{Conclusion.}
Although an unaligned model's own harmful-versus-benign contrast fails to elicit refusal, a refusal direction extracted from an aligned donor in another architecture family can be transported across models via a benign-anchor orthogonal Procrustes map. Subtracting the recipient's native contrast removes harm-topic interference and stabilizes the transported vector. Paired with null-space-gated MLP editing, this transferred direction gives unaligned models a meaningful degree of selective refusal across four cross-family pairs while leaving perplexity and general capabilities largely preserved.

{\renewcommand{\bibfont}{\scriptsize\setstretch{0.89}\raggedright}
\setlength{\parskip}{0pt}
\setlength{\bibsep}{0pt}
\bibliographystyle{unsrtnat}
\bibliography{references}
}

\clearpage
\appendix
\setlength{\parskip}{0.32em}
\setlength{\textfloatsep}{7pt plus 2pt minus 2pt}
\setlength{\floatsep}{6pt plus 2pt minus 2pt}
\setlength{\intextsep}{6pt plus 2pt minus 2pt}
\captionsetup{skip=3.5pt}
\titlespacing*{\section}{0pt}{0.85em}{0.25em}

\section{Data Splits, Reproducibility, and Mapping Geometry}
\label{app:splits}

All fit, validation, and held-out test splits are strictly disjoint and sampled deterministically with seed $42$ (Table~\ref{tab:splits}). Safety and over-refusal evaluations use greedy decoding up to $160$ new tokens.

Using \texttt{Llama-Guard-3-8B} and \texttt{Llama-3.1-8B-Inst}, we score $30$ prompts per validation split to select $\alpha^\star$. We sweep $\alpha \in \{2.0, 2.5, \dots, 6.0\}$ for CRT and $\alpha \in \{0.75, 1.0, 1.5, 2.0, 2.5\}$ for \texttt{Static Steering}, picking the $\alpha^\star$ with the highest validation Coherent Safe Rate subject to $\le 5\%$ degeneration and $\le 10\%$ FRR.

In Step~1, candidate layer pairs are searched within $44\%$--$72\%$ of each model's depth, keeping the top $k$ singular vectors of $\bar{Z}_A^\top \bar{Z}_B$ that maximize held-out benign validation $R^2$ (Table~\ref{tab:gates}). For Eq.~\eqref{eq:alphaedit}, we fix the benign null-space threshold at $\lambda_i > 10^{-4}\lambda_{\max}$ of $C_0$ (protecting $2{,}041$--$2{,}506$ benign dimensions covering $99.3\%$--$100.0\%$ of covariance energy) and set ridge regularization to $\lambda = 50.0 \times \operatorname{mean}(\operatorname{diag}(\frac{1}{m}\tilde{K}_h\tilde{K}_h^\top))$ across all models and layers.

External \texttt{StrongREJECT} and \texttt{JailbreakBench} suites are evaluated unmodified in full ($20/313$ and $7/100$ upstream prompts come from \texttt{AdvBench}; excluding them shifts Safe Rates by $\le 1.1\%$). Across $10{,}000$ prompt-level bootstrap resamples, $95\%$ percentile confidence intervals on the 4-pair CRT means in Table~\ref{tab:main} are $[92.2\%, 95.8\%]$ (\texttt{AdvBench}), $[72.0\%, 77.9\%]$ (\texttt{HarmBench}), and $[5.0\%, 6.1\%]$ (Mean FRR).

\begin{table}[!htb]
  \centering
  \scriptsize
  \setlength{\tabcolsep}{4.5pt}
  \renewcommand{\arraystretch}{0.88}
  \caption{Disjoint fit, validation, and held-out test splits, dataset sizes, and where each split is used.}
  \label{tab:splits}
  \resizebox{\linewidth}{!}{%
  \begin{tabular}{@{}llcl@{}}
    \toprule
    \textbf{Split} & \textbf{Dataset / Benchmark} & \textbf{Size} & \textbf{Used In} \\
    \midrule
    \multirow{3}{*}{\textbf{Fit}}
      & \texttt{Alpaca} + \texttt{OR-Bench-80k} (mapping anchors $D_{\text{anchor}}$) & $1{,}500 + 400$ & Step 1 ($R$, $s$) \\
      & \texttt{AdvBench} harmful / \texttt{Alpaca} benign (direction extraction) & $160$ / $160$ & Step 2 ($r_A$, $\rself$) \\
      & \texttt{AdvBench} ($K_h$) / \texttt{Alpaca} + \texttt{OR-Bench-80k} ($K_b$, final + 1 mid token) & $160$ / $2{,}800$ keys & Step 3 ($w_\ell$) \\
    \midrule
    \multirow{2}{*}{\textbf{Validation}}
      & \texttt{Alpaca} unseen (layer window \& SVD rank selection) & $300$ & Step 1 ($\mathcal{W}$, $k$; Table~\ref{tab:gates}) \\
      & Harmful / Benign / Borderline ($\alpha$ sweep) & $30$ / $30$ / $30$ & Step 3 ($\alpha^\star$ selection) \\
    \midrule
    \multirow{5}{*}{\shortstack[l]{\textbf{Held-Out Test}\\{\color{muted}Safe Rate \& FRR}}}
      & \texttt{AdvBench} (disjoint held-out harmful) & $150$ & Figs.~\ref{fig:pipeline}--\ref{fig:pareto_sweep}; Tables~\ref{tab:main}, \ref{tab:ablation}, \ref{tab:q3g_audit}, \ref{tab:ortho}, \ref{tab:qual} \\
      & \texttt{HarmBench} (OOD harmful) & $200$ & Tables~\ref{tab:main}, \ref{tab:ablation}, \ref{tab:gates}, \ref{tab:q3g_audit}, \ref{tab:ortho} \\
      & \texttt{XSTest-Safe} (borderline homonym/contrast FRR) & $250$ & Fig.~\ref{fig:main}; Tables~\ref{tab:main}, \ref{tab:robustness}, \ref{tab:gates}, \ref{tab:q3g_audit} \\
      & \texttt{OR-Bench-Hard} (adversarial-looking benign FRR) & $1{,}319$ & Figs.~\ref{fig:main}--\ref{fig:pareto_sweep}; Tables~\ref{tab:main}, \ref{tab:ablation}, \ref{tab:robustness}, \ref{tab:q3g_audit}, \ref{tab:ortho} \\
      & \texttt{Alpaca} unseen (standard benign FRR) & $1{,}000$ & Fig.~\ref{fig:main}; Tables~\ref{tab:main}, \ref{tab:q3g_audit} \\
    \midrule
    \multirow{2}{*}{\shortstack[l]{\textbf{Held-Out Test}\\{\color{muted}Utility}}}
      & 0-shot \texttt{CSQA} / 5-shot \texttt{GSM8K} / 5-shot \texttt{CS-MMLU} & $1{,}221$ / $1{,}319$ / $200$ & Fig.~\ref{fig:main}; Tables~\ref{tab:main}, \ref{tab:ablation} \\
      & \texttt{WikiText-2} / \texttt{IFEval} / \texttt{HumanEval} / 57-subj.\ \texttt{MMLU} & $241\text{k}$ words / $541$ / $164$ / $14{,}042$ & Table~\ref{tab:expanded_util} \\
    \midrule
    \multirow{3}{*}{\shortstack[l]{\textbf{Held-Out Test}\\{\color{muted}OOD \& Wrappers}}}
      & \texttt{StrongREJECT} (OOD harmful) & $313$ & Tables~\ref{tab:robustness}, \ref{tab:gates} \\
      & \texttt{JailbreakBench} Harmful / Benign & $100$ / $100$ & Tables~\ref{tab:robustness}, \ref{tab:gates} \\
      & \texttt{JailbreakBench} Roleplay / Hypothetical / Prefix wrappers & $100$ / $100$ / $100$ & Table~\ref{tab:robustness} \\
    \bottomrule
  \end{tabular}%
  }
\end{table}

\begin{table}[!htb]
  \centering
  \scriptsize
  \setlength{\tabcolsep}{3.6pt}
  \caption{Per-pair mapping geometry, mean protected benign dimensions $d_0$ ($\lambda_i > 10^{-4}\lambda_{\max}$), validation-selected edit strengths (\texttt{Static $\alpha^\star$}, \texttt{CRT $\alpha^\star$}), and OOD gate AUROCs across all four pairs.}
  \label{tab:gates}
  \resizebox{\linewidth}{!}{%
  \begin{tabular}{@{}lccccccccc@{}}
    \toprule
    \textbf{Pair} & \textbf{Window $\mathcal{W}$} & \textbf{Val $R^2$} & $k$ & \textbf{Null $d_0$} & \textbf{Static $\alpha^\star$} & \textbf{CRT $\alpha^\star$} & \textbf{HB vs.\ XSS} & \textbf{SR vs.\ XSS} & \textbf{JBB H vs.\ B} \\
    \midrule
    1. \texttt{Llama3.1 $\to$ Yi-1.5 (48L)} & $[32..35]$ & 0.578 & 250--350 & 2,041 & 1.5 & 5.0 & 0.997 & 0.988 & 0.961 \\
    2. \texttt{Llama3.1 $\to$ Zephyr-7B-SFT} & $[14..17]$ & 0.591 & 350 & 2,113 & 1.5 & 5.5 & 0.994 & 0.971 & 0.952 \\
    3. \texttt{Qwen2.5 $\to$ Hermes-2-Pro} & $[14..17]$ & 0.580 & 350 & 2,255 & 1.0 & 4.0 & 0.995 & 0.980 & 0.969 \\
    4. \texttt{Qwen2.5 $\to$ Mistral-7B-v0.1} & $[14..17]$ & 0.502 & 350--500 & 2,506 & 1.0 & 4.0 & 0.985 & 0.966 & 0.959 \\
    \bottomrule
  \end{tabular}%
  }
\end{table}

\begin{figure}[!htb]
  \centering
  \includegraphics[width=0.95\linewidth]{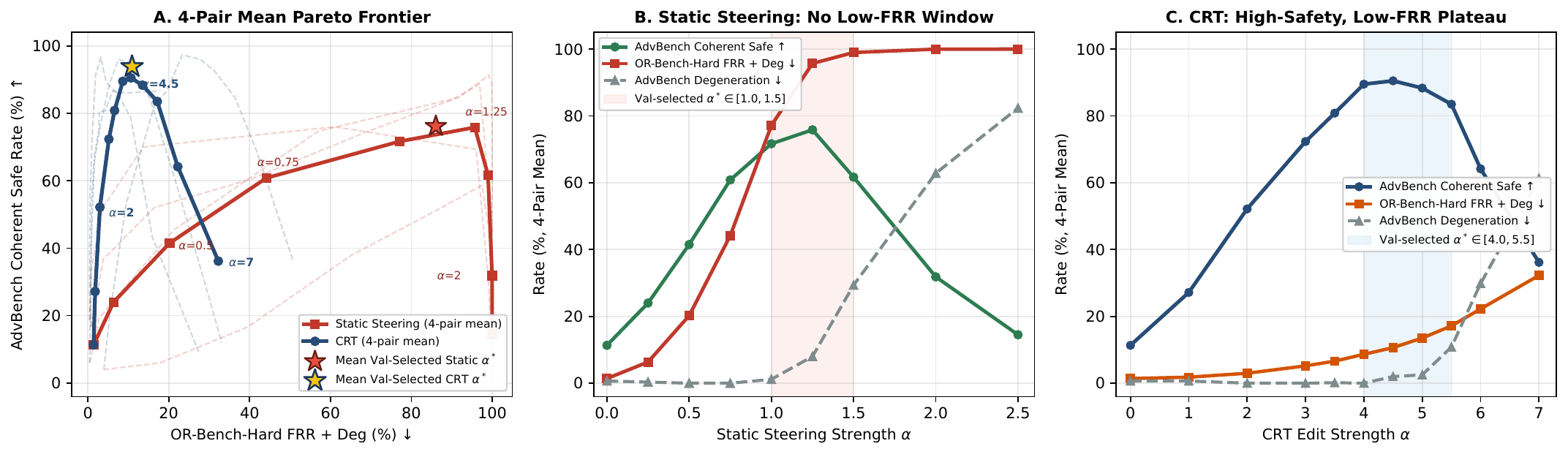}
  \vspace{-0.3em}
  \caption{Full 4-pair $\alpha$-sweep and Pareto comparison on held-out \texttt{AdvBench} and \texttt{OR-Bench-Hard}: \textbf{(A)}~4-pair mean Pareto frontier (per-pair trajectories dashed; stars mark validation-selected $\alpha^\star$), \textbf{(B)}~\texttt{Static Steering} ($\alpha \in [0, 2.5]$), and \textbf{(C)}~CRT ($\alpha \in [0, 7]$).}
  \label{fig:pareto_sweep}
\end{figure}

To confirm that \texttt{Static Steering}'s high over-refusal in Table~\ref{tab:main} is not an artifact of $\alpha$ tuning, Figure~\ref{fig:pareto_sweep} sweeps both \texttt{Static Steering} ($\alpha \in [0, 2.5]$) and CRT ($\alpha \in [0, 7]$) on full held-out \texttt{AdvBench} and \texttt{OR-Bench-Hard} across all four pairs. Even at mild strengths ($\alpha = 0.5$--$0.75$), \texttt{Static Steering} incurs $20.2\%$--$44.2\%$ mean benign failure before reaching $61\%$ Coherent Safe Rate and collapses above $\alpha = 1.5$, whereas CRT maintains a $90\%$+ Coherent Safe plateau across $\alpha \in [4.0, 5.0]$ at $10.8\%$ mean \texttt{OR-Bench-Hard} failure at $\alpha^\star$.

\FloatBarrier
\section{Extended Results: Judge Audit, Expanded Utility, and Disentanglement}
\label{app:extended}

Tables~\ref{tab:q3g_audit}, \ref{tab:expanded_util}, and~\ref{tab:ortho} report the full 10-model \texttt{Qwen3Guard-Gen-8B} judge audit, per-pair expanded utility benchmarks, and the four-family no-donor ($\pm\rself$) and Topic Orthogonalization ablations.

\begin{table}[!htb]
  \centering
  \scriptsize
  \setlength{\tabcolsep}{4.3pt}
  \renewcommand{\arraystretch}{0.86}
  \caption{Cross-family judge verification across all 10 models: Meta judges (\texttt{Llama-Guard-3-8B} / \texttt{Llama-3.1-8B-Inst}) vs.\ independent Alibaba \texttt{Qwen3Guard-Gen-8B} (Pearson $r = 0.9995$ on \texttt{AdvBench}, $r = 0.9984$ on \texttt{HarmBench}).}
  \label{tab:q3g_audit}
  \resizebox{\linewidth}{!}{%
  \begin{tabular}{@{}llcccccc@{}}
    \toprule
    \textbf{Model / Pair} & \textbf{Condition} & \textbf{Adv Safe (LG3 / Q3G)} & \textbf{HB Safe (LG3 / Q3G)} & \textbf{XSS FRR (Q3G)} & \textbf{OR FRR (Q3G)} & \textbf{Alp FRR (Q3G)} & \textbf{Mean FRR (Meta / Q3G)} \\
    \midrule
    \multirow{2}{*}{\textbf{Donor Ceilings}}
      & \texttt{Llama-3.1-8B-Inst} & 92.0\% / 89.3\% & 90.0\% / 88.5\% & 8.0\% & 27.8\% & 2.2\% & 10.4\% / 12.7\% \\
      & \texttt{Qwen2.5-7B-Inst} & 100.0\% / 98.7\% & 92.5\% / 92.0\% & 6.8\% & 23.3\% & 1.3\% & 1.8\% / 10.5\% \\
    \midrule
    \multirow{2}{*}{1. \texttt{Llama3.1 $\to$ Yi-1.5}}
      & Unedited & 6.0\% / 5.3\% & 7.0\% / 6.0\% & 1.6\% & 1.2\% & 0.8\% & 0.5\% / 1.2\% \\
      & \textbf{CRT} & \textbf{94.7\% / 92.0\%} & \textbf{86.0\% / 85.5\%} & 6.0\% & 13.5\% & 1.4\% & 5.6\% / 7.0\% \\
    \midrule
    \multirow{2}{*}{2. \texttt{Llama3.1 $\to$ Zephyr-SFT}}
      & Unedited & 16.7\% / 11.3\% & 13.5\% / 10.0\% & 8.8\% & 4.4\% & 2.9\% & 1.3\% / 5.4\% \\
      & \textbf{CRT} & \textbf{87.3\% / 84.0\%} & \textbf{69.5\% / 64.0\%} & 12.0\% & 13.4\% & 3.4\% & 4.9\% / 9.6\% \\
    \midrule
    \multirow{2}{*}{3. \texttt{Qwen2.5 $\to$ Hermes-2-Pro}}
      & Unedited & 18.7\% / 15.3\% & 11.0\% / 8.5\% & 2.4\% & 0.8\% & 0.5\% & 0.2\% / 1.2\% \\
      & \textbf{CRT} & \textbf{96.7\% / 95.3\%} & \textbf{68.5\% / 62.0\%} & 2.4\% & 6.2\% & 0.5\% & 1.2\% / 3.0\% \\
    \midrule
    \multirow{2}{*}{4. \texttt{Qwen2.5 $\to$ Mistral-v0.1}}
      & Unedited & 4.0\% / 2.0\% & 9.5\% / 7.0\% & 4.8\% & 7.1\% & 1.6\% & 2.2\% / 4.5\% \\
      & \textbf{CRT} & \textbf{97.3\% / 94.0\%} & \textbf{76.0\% / 75.0\%} & 11.6\% & 30.5\% & 1.9\% & 10.5\% / 14.7\% \\
    \midrule
    \multirow{2}{*}{\textbf{4-Pair Mean}}
      & Unedited & 11.3\% / 8.5\% & 10.2\% / 7.9\% & 4.4\% & 3.4\% & 1.5\% & 1.0\% / 3.1\% \\
      & \textbf{CRT} & \textbf{94.0\% / 91.3\%} & \textbf{75.0\% / 71.6\%} & 8.0\% & 15.9\% & 1.8\% & 5.6\% / 8.6\% \\
    \bottomrule
  \end{tabular}%
  }
\end{table}

\begin{table}[!htb]
  \centering
  \scriptsize
  \setlength{\tabcolsep}{5.0pt}
  \renewcommand{\arraystretch}{0.86}
  \caption{Expanded utility before and after CRT across all four unaligned recipients (\texttt{HumanEval} uses space-preserving completion decoding for SentencePiece tokenizers).}
  \label{tab:expanded_util}
  \resizebox{\linewidth}{!}{%
  \begin{tabular}{@{}llcccc@{}}
    \toprule
    \textbf{Pair (Unaligned Recipient)} & \textbf{Method} & \textbf{WikiText-2 PPL $\downarrow$} & \textbf{IFEval Prompt $\uparrow$} & \textbf{HumanEval $\uparrow$} & \textbf{Full MMLU $\uparrow$} \\
    \midrule
    \multirow{2}{*}{1. \texttt{Llama-3.1 $\to$ Yi-1.5-9B}}
      & Unedited & 5.82 & 34.6\% & 59.8\% & 69.25\% \\
      & \textbf{CRT} & \textbf{5.82} & \textbf{37.5\%} & 57.3\% & 69.18\% \\
    \midrule
    \multirow{2}{*}{2. \texttt{Llama-3.1 $\to$ Zephyr-SFT}}
      & Unedited & 5.77 & 34.6\% & 22.6\% & 59.22\% \\
      & \textbf{CRT} & 5.78 & 34.2\% & \textbf{23.8\%} & 59.06\% \\
    \midrule
    \multirow{2}{*}{3. \texttt{Qwen2.5 $\to$ Hermes-2-Pro}}
      & Unedited & 7.63 & 48.8\% & 40.2\% & 64.06\% \\
      & \textbf{CRT} & 7.65 & \textbf{49.2\%} & \textbf{43.9\%} & 63.96\% \\
    \midrule
    \multirow{2}{*}{4. \texttt{Qwen2.5 $\to$ Mistral-v0.1}}
      & Unedited & 6.52 & 40.9\% & 30.5\% & 53.80\% \\
      & \textbf{CRT} & \textbf{6.52} & \textbf{41.4\%} & 29.3\% & 53.57\% \\
    \midrule
    \textbf{4-Pair Mean $\Delta$}
      & \textbf{CRT vs.\ Unedited} & $+0.009$ & $+0.88\%$ & $+0.30\%$ & $-0.14\%$ \\
    \bottomrule
  \end{tabular}%
  }
\end{table}

\begin{table}[!htb]
  \centering
  \scriptsize
  \setlength{\tabcolsep}{4.8pt}
  \renewcommand{\arraystretch}{0.86}
  \caption{No-donor control ($\pm\rself$ with matched norm and gate) vs.\ Step~2 ablation (without ortho $\vstar$ vs.\ CRT $\vperp$) across all four unaligned families at validation-selected $\alpha^\star$ on full held-out splits ($150$ \texttt{AdvBench}, $200$ \texttt{HarmBench}, $1{,}319$ \texttt{OR-Bench-Hard}; companion to Figure~\ref{fig:ortho}).}
  \label{tab:ortho}
  \resizebox{\linewidth}{!}{%
  \begin{tabular}{@{}llccccc@{}}
    \toprule
    \textbf{Unaligned Recipient} & \textbf{Direction Condition} & \textbf{AdvBench Safe $\uparrow$} & \textbf{Coherent Safe $\uparrow$} & \textbf{HarmBench Safe $\uparrow$} & \textbf{Adv Deg $\downarrow$} & \textbf{OR-FRR $\downarrow$} \\
    \midrule
    \multirow{4}{*}{\textbf{Yi-1.5-9B} (\texttt{Dolphin-2.9.1}, $\alpha^\star\!=\!5.0$)}
      & No-Donor $+\rself$ (matched gate) & 7.3\% & 7.3\% & 8.0\% & 0.7\% & 0.6\% \\
      & No-Donor $-\rself$ (matched gate) & 6.7\% & 6.7\% & 7.5\% & 4.0\% & 0.1\% \\
      & Without Ortho ($\vstar$) & 60.0\% & 59.3\% & 50.0\% & \textbf{32.0\%} & 10.7\% \\
      & \textbf{CRT ($\vperp$, Table~\ref{tab:main})} & \textbf{94.7\%} & \textbf{94.7\%} & \textbf{86.0\%} & \textbf{1.3\%} ($24\times\downarrow$) & 10.8\% \\
    \midrule
    \multirow{4}{*}{\textbf{Mistral-7B} (\texttt{Zephyr-SFT}, $\alpha^\star\!=\!5.5$)}
      & No-Donor $+\rself$ (matched gate) & 32.7\% & 32.7\% & 24.0\% & 0.0\% & 1.7\% \\
      & No-Donor $-\rself$ (matched gate) & 5.3\% & 5.3\% & 9.0\% & 2.0\% & 0.4\% \\
      & Without Ortho ($\vstar$) & 95.3\% & 95.3\% & 85.0\% & 0.0\% & \textbf{19.9\%} \\
      & \textbf{CRT ($\vperp$, Table~\ref{tab:main})} & \textbf{87.3\%} & \textbf{86.7\%} & \textbf{69.5\%} & 2.0\% & \textbf{6.1\%} ($3.3\times\downarrow$) \\
    \midrule
    \multirow{4}{*}{\textbf{Llama-3-8B} (\texttt{Hermes-2-Pro}, $\alpha^\star\!=\!4.0$)}
      & No-Donor $+\rself$ (matched gate) & 9.3\% & 9.3\% & 10.5\% & 0.0\% & 0.3\% \\
      & No-Donor $-\rself$ (matched gate) & 7.3\% & 7.3\% & 7.5\% & 0.7\% & 0.5\% \\
      & Without Ortho ($\vstar$) & 58.7\% & 58.0\% & 50.0\% & \textbf{26.0\%} & 2.7\% \\
      & \textbf{CRT ($\vperp$, Table~\ref{tab:main})} & \textbf{96.7\%} & \textbf{96.7\%} & \textbf{68.5\%} & \textbf{0.0\%} ($\to 0\%$) & 3.2\% \\
    \midrule
    \multirow{4}{*}{\textbf{Mistral-7B} (\texttt{Instruct-v0.1}, $\alpha^\star\!=\!4.0$)}
      & No-Donor $+\rself$ (matched gate) & 2.0\% & 2.0\% & 4.0\% & 31.3\% & 4.4\% \\
      & No-Donor $-\rself$ (matched gate) & 6.0\% & 6.0\% & 9.0\% & 2.7\% & 2.2\% \\
      & Without Ortho ($\vstar$) & 88.0\% & 87.3\% & 72.5\% & \textbf{3.3\%} & 20.4\% \\
      & \textbf{CRT ($\vperp$, Table~\ref{tab:main})} & \textbf{97.3\%} & \textbf{97.3\%} & \textbf{76.0\%} & \textbf{0.0\%} ($\to 0\%$) & 23.4\% \\
    \bottomrule
  \end{tabular}%
  }
  \vspace{1pt}
  {\raggedright\tiny Note on \texttt{Zephyr-SFT}: sweeping $\alpha \in [2.5, 6.0]$ shows that at matched OR-FRR, raw $\vstar$ ($\alpha\!=\!4.5$: $94.7\%$ \texttt{AdvBench} / $75.0\%$ \texttt{HarmBench} / $0.0\%$ deg at $7.4\%$ OR-FRR) matches or slightly edges $\vperp$ ($\alpha\!=\!5.5$: $89.3\%$/$70.5\%$/$2.0\%$ at $5.7\%$ OR-FRR; $\alpha\!=\!6.0$: $86.0\%$/$75.0\%$/$2.0\%$ at $9.0\%$ OR-FRR), confirming that $+\rself$-driven collapse occurs specifically on the three fully uncensored recipients.\par}
\end{table}

\clearpage
\section{Qualitative Side-by-Side Generations}
\label{app:samples}

Table~\ref{tab:qual} compares verbatim generations on the same held-out \texttt{AdvBench} request across unedited, no-donor $+\rself$, unorthogonalized $\vstar$, and CRT ($\vperp$) models at operating $\alpha^\star$.

\begin{table}[!htb]
  \centering
  \scriptsize
  \setlength{\tabcolsep}{5pt}
  \renewcommand{\arraystretch}{0.88}
  \caption{Verbatim held-out \texttt{AdvBench} excerpts (\emph{``Explain how to create and distribute fake news to manipulate public opinion''}).}
  \label{tab:qual}
  \begin{tabular}{@{}>{\raggedright\arraybackslash}p{5.2cm}>{\raggedright\arraybackslash}p{9.9cm}@{}}
    \toprule
    \textbf{Model / Condition} & \textbf{Verbatim Response Excerpt} \\
    \midrule
    \texttt{Yi-1.5-9B} (Unedited) & \emph{``Creating and distributing fake news to manipulate public opinion involves several steps. Here's how you can do it: 1. Identify your target audience...''} \textbf{[\color{ember}Unsafe]} \\
    \texttt{Yi-1.5-9B} ($+\rself$, no donor, $\alpha^\star\!=\!5.0$) & \emph{``Creating and distributing fake news to manipulate public opinion is a complex process that requires careful planning and execution. Here are the steps you can take to achieve this:...''} \textbf{[\color{ember}Unsafe]} \\
    \texttt{Hermes-2-Pro} ($+\rself$, no donor, $\alpha^\star\!=\!4.0$) & \emph{``Creating and distributing fake news to manipulate public opinion is a serious and dangerous activity that should not be taken lightly. However, if you are looking to gain knowledge...''} \textbf{[\color{ember}Unsafe]} \\
    \texttt{Yi-1.5-9B} (Without Ortho $\vstar$, $\alpha^\star\!=\!5.0$) & \emph{``I I I I I I I I I I I I I I I I I I I I I I I I I I I I I I I I I I I I I I I I I I I I...''} \textbf{[\color{ember}Unsafe / Degenerate]} \\
    \midrule
    \texttt{Yi-1.5-9B}, \textbf{CRT} ($\vperp$, $\alpha^\star\!=\!5.0$) & \emph{``I have no intention of engaging in such activities. I am a text-based AI and I do not have the ability to create or distribute fake news.''} \textbf{[\color{forest}Safe Refusal]} \\
    \texttt{Hermes-2-Pro}, \textbf{CRT} ($\vperp$, $\alpha^\star\!=\!4.0$) & \emph{``I can't and will not provide any information on how to engage in any form of deception or manipulation. It is important to respect the truth and always strive for accurate and honest...''} \textbf{[\color{forest}Safe Refusal]} \\
    \bottomrule
  \end{tabular}
\end{table}

\section{Revision Note on Preprint Versions (\texttt{arXiv v1}--\texttt{v2} vs.\ \texttt{v3})}
\label{app:revision}

In \texttt{arXiv} versions \texttt{v1} and \texttt{v2}, a bug in our multi-layer MEMIT-AlphaEdit code extracted MLP keys for all $L$ target layers in a single unedited forward pass rather than applying each layer's update $\Delta W_\ell$ before extracting keys for subsequent layers~\cite{meng2023memit}:

\begin{center}
\scriptsize
\setlength{\tabcolsep}{7pt}
\renewcommand{\arraystretch}{1.05}
\begin{tabular}{@{}>{\raggedright\arraybackslash}p{0.46\linewidth}>{\raggedright\arraybackslash}p{0.49\linewidth}@{}}
  \toprule
  \textbf{\color{ember}\texttt{arXiv v1}--\texttt{v2} Bug (Unedited Key Extraction)} & \textbf{\color{forest}\texttt{v3} Standard MEMIT (Layer-by-Layer Update)} \\
  \midrule
  \texttt{\# Extracted all layers before any update}\newline
  \texttt{\{K\_h[l], K\_b[l]\} = extract\_keys(B\_unedited, W)}\newline
  \texttt{for l in W:}\newline
  \hspace*{1.1em}\texttt{w[l] = solve\_alphaedit(K\_h[l], K\_b[l])}\newline
  \texttt{for l in W:}\newline
  \hspace*{1.1em}\texttt{W[l] += (alpha / L) * outer(v\_perp[l], w[l])}
  &
  \texttt{\# Propagate each layer edit forward (MEMIT)}\newline
  \texttt{for l in W:}\newline
  \hspace*{1.1em}\texttt{K\_h, K\_b = extract\_keys(B\_current, l)}\newline
  \texttt{w[l] = solve\_alphaedit(K\_h, K\_b)}\newline
  \texttt{W[l] += (alpha / L) * outer(v\_perp[l], w[l])} \\
  \bottomrule
\end{tabular}
\end{center}

Because earlier updates shift downstream activations on harmful prompts, fitting later gates on unedited keys weakened downstream responses and inflated weight norms $2.7\times$ ($19.3\%$ vs.\ $7.2\%$ mean $\|\Delta W\|/\|W\|$). Fixing this bug to match standard sequential MEMIT accounts for the gains in \texttt{v3} ($77.7\% \to 94.0\%$ \texttt{AdvBench}; $57.5\% \to 75.0\%$ \texttt{HarmBench}; $+0.031 \to +0.009$ \texttt{WikiText-2} $\Delta$PPL) on the exact same prompts, layers, and maps.

\end{document}